\documentclass[lettersize,journal]{IEEEtran}

\IEEEoverridecommandlockouts                              

\usepackage[T1]{fontenc}

\usepackage{amsmath} 
\usepackage{amssymb} 
\usepackage{amsbsy}

\usepackage{mathtools}
\usepackage{arydshln} 

\usepackage{enumerate}
\usepackage{listings}

\usepackage{bm}

\usepackage{graphicx} 

\usepackage{subcaption} 
\usepackage[font=footnotesize,labelfont=bf]{caption}

\usepackage{hyperref} 

\usepackage{tikz}
\usetikzlibrary{arrows.meta}
\usepackage{tcolorbox} 

\usepackage{cite}
\usepackage{cleveref} 

\usepackage[ruled,vlined]{algorithm2e}

\usepackage{grffile}

\usepackage{threeparttable} 
\usepackage{tabularx} 
\usepackage{booktabs} 
\usepackage{multirow} 
\usepackage{makecell}  

\usepackage{lipsum} 

\usepackage[switch]{lineno} 

\usepackage{cancel} 
\usepackage[normalem]{ulem} 

\usepackage{circledsteps} 

\newcommand{\hyperfootnote}[1][]{\def\ArgI\hyperfootnoteRelay}
\newcommand\hyperfootnoteRelay[2][]{\href{#1#2}{\ArgI}\footnote{\href{#1#2}{#2}}}

\usepackage{orcidlink}

\newif\ifANONREVIEW
\ANONREVIEWfalse 

\begin{document}


\newcommand{\TitleText}{Collaborative Human-Robot Manipulation for Composite Layup Applications}
\title{\TitleText}


\author{%
\thanks{Manuscript received 99 Marcober 9999; accepted 99 Aprober 999. Date
of publication 99 Janbery 9999; date of current version 99 Julner 9999. This article was recommended for publication by Associate Editor X. Xxxxx and Editor Y. Yyyyyyy upon evaluation of the reviewers’ comments. %
\ifANONREVIEW
\else
    \textit{(Corresponding author: Burak Aksoy.)}
\fi
}
\ifANONREVIEW
\else
    Burak Aksoy\orcidlink{0009-0000-1942-3976}~\IEEEmembership{,~Member,~IEEE},
    John T.~Wen\orcidlink{0000-0002-5123-5411}~\IEEEmembership{,~Life Fellow,~IEEE}
    \thanks{Burak Aksoy is with Intuitive Surgical, Sunnyvale, CA 94086 USA (e-mail: burakaksoy20@gmail.com).}
    \thanks{John T.~Wen is with Electrical, Computer, and Systems Engineering, Rensselaer Polytechnic Institute, Troy, NY 12180 USA (e-mail: wenj@rpi.edu)}
\fi
\thanks{This article has supplementary downloadable material available at http://ieeexplore.ieee.org, provided by the authors. 
}
\thanks{Digital Object Identifier XX.XXXX/LRA.9999.9999999}
}

\ifANONREVIEW
\else
    \markboth{Submitted to IEEE ROBOTICS AND AUTOMATION LETTERS, Special issue on Robot Manipulation of Deformable Objects} 
    {Aksoy \MakeLowercase{\textit{et al.}}: \TitleText}
\fi

\IEEEpubid{0000--0000/00\$00.00~\copyright~9999 IEEE}

\maketitle


\begin{abstract} 
\looseness=-1
Composite layup, in which fiber-reinforced adhesive sheets are applied to molds, is a labor-intensive manufacturing process requiring precise material handling to prevent wrinkles and misalignment. Complex mold geometries further complicate the task, requiring coordinated sheet support as contact and attachment conditions evolve during manual pressing. 
This paper presents a collaborative human-robot manipulation framework for composite layup using mobile manipulators. 
The proposed dual-mode control architecture supports cooperative transportation that accounts for obstacles and stress, followed by layup operations involving tacky contacts.
During transportation, control barrier functions enforce safety constraints using real-time constraint gradients estimated via position-based dynamics simulations. 
During layup, robots adapt their holding poses to the evolving attachment boundary, using simulation-estimated forces together with operator guidance to maintain sheet tautness while limiting detachment forces. 
Simulation and physical experiments demonstrate successful collaborative layup on a curved mandrel surface with limited wrinkles while reducing the need for additional manual sheet support.  A ROS-based implementation has been released to facilitate reproducibility and future development.
\end{abstract}


\section{Introduction}
\label{sec:introduction}
\looseness=-1 

\begin{figure}[!tp]
    \centering
    \begin{subfigure}[h]{0.49\columnwidth}
        \centering
        \includegraphics[width=1.0\linewidth]{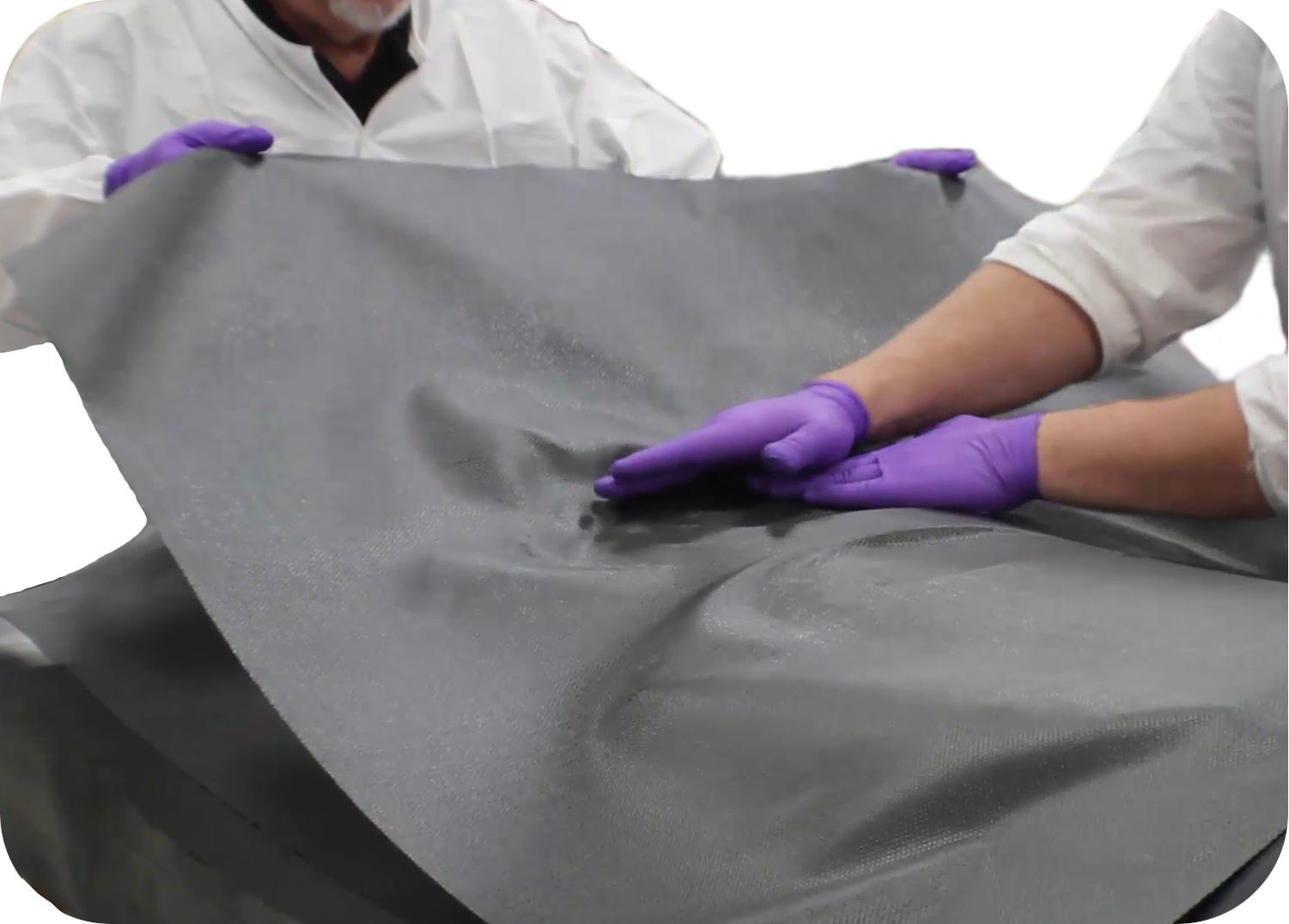}
    \end{subfigure}
    \begin{subfigure}[h]{0.49\columnwidth}
        \centering
        \includegraphics[width=1.0\linewidth]{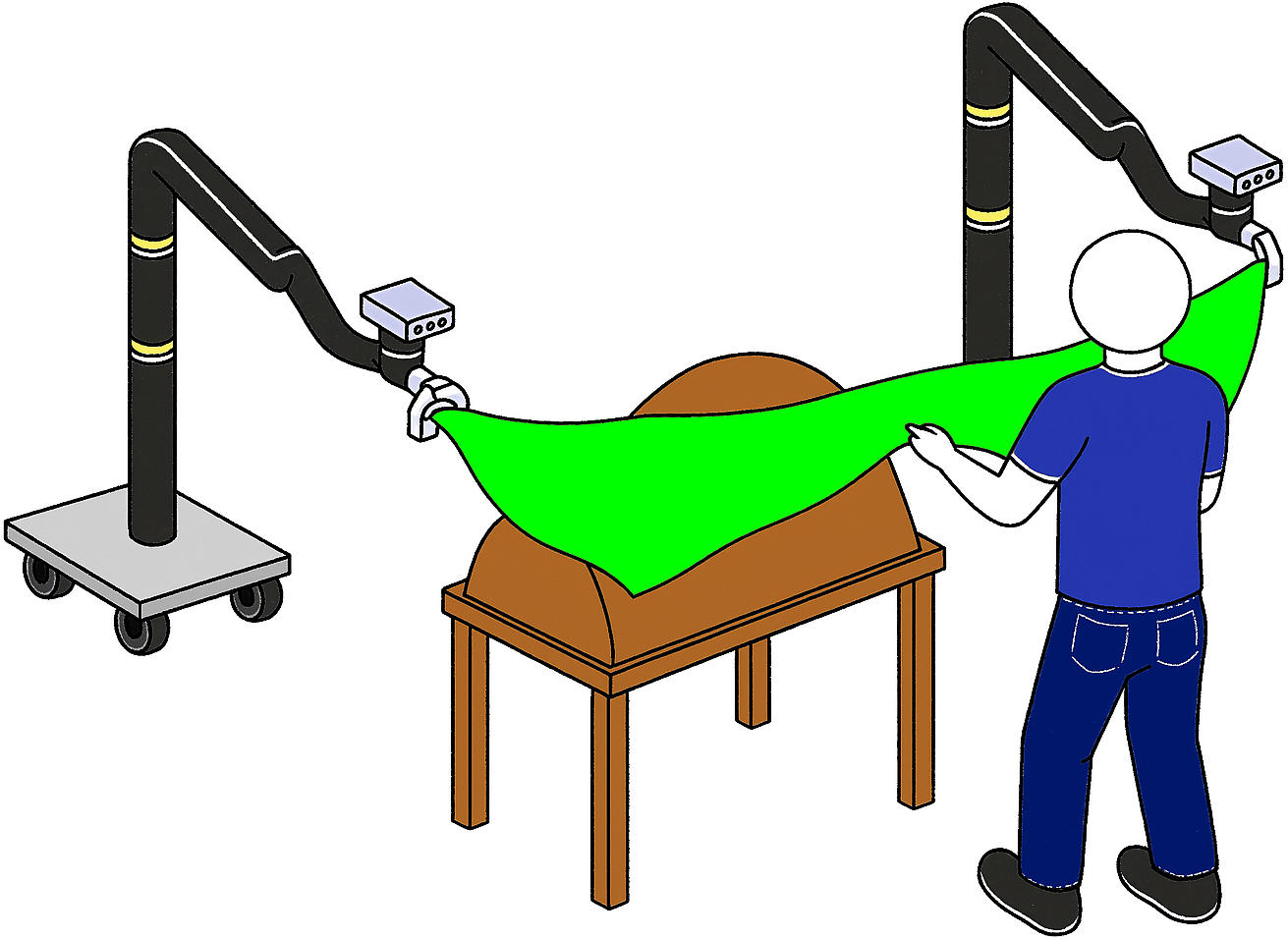}
    \end{subfigure}
    \caption{Manual and robot-assisted composite layup. In manual layup (left), an operator presses a tacky composite sheet onto a mold while managing the unsupported material. In the proposed collaborative setting (right), mobile manipulators support the unattached sheet as the operator performs the layup.}
    \label{fig:composite-layup-cartoon}
\end{figure}

\IEEEPARstart{C}{omposite} layup is a critical manufacturing process for producing lightweight and high-strength structures in aerospace, automotive, and marine industries. The process involves precisely placing layers of fiber-reinforced sheets, such as carbon fiber or fiberglass, onto complex mold surfaces. Operators must manually align the sheets, press them onto the mold, and smooth out wrinkles while maintaining appropriate tension as illustrated in Fig.~\ref{fig:composite-layup-cartoon}. For large or intricately shaped parts, supporting the unattached portions of the sheet becomes increasingly challenging as the material progressively adheres to the mold. Consequently, composite layup remains a largely manual, multi-person, and labor-intensive process.

Robotic assistance offers a promising approach to improve the consistency and efficiency of deformable object manipulation tasks, including composite layup~\cite{2018sanchez,2024aksoy}. Prior work has demonstrated responsive force-based layup~\cite{2017flixeder_layup} and industrial human--robot draping frameworks~\cite{2020-YC-thesis,2026terreran_draping}. However, collaborative composite layup involves distinct manipulation challenges as the task progresses from open-sheet transportation to contact-intensive, progressive mold attachment. During transportation, robots must avoid obstacles and prevent excessive material stress while cooperatively carrying the sheet. During layup, the robots must adapt their support to evolving attachment conditions, maintaining sheet tautness without applying excessive forces that could detach adhered regions.

\IEEEpubidadjcol

This paper presents a collaborative human-robot manipulation framework for composite layup using mobile manipulators. The proposed dual-mode architecture coordinates safety-constrained cooperative transportation with human-guided layup under evolving material attachment conditions. During transportation, Control Barrier Functions (CBFs) impose obstacle avoidance and material stress constraints, with constraint gradients estimated in real time through Position-Based Dynamics (PBD) simulations. During layup, robots adapt their holding poses in response to operator-specified attachment states, using simulation-estimated holding and attachment forces to maintain sheet tautness while limiting detachment loads. 
The key contribution of this paper is to extend the sheet transport framework \cite{2024aksoy} to the layup phase with appropriate adjustment of the control barrier functions and also enhancing sheet stress avoidance by replacing geometric stretch proxies with real-time PBD-estimated holding and attachment forces.
At the end of the transport phase, the operator signals the start of the layup phase.  A key aspect is the tracking of the attached portion of the sheet and the modification of the control barrier function based on the progressively updated free sheet boundary. 

The proposed framework is evaluated through simulation and a physical demonstration of collaborative layup on a curved mandrel. The results demonstrate successful robot-assisted layup with limited wrinkling and reduced need for manual sheet support. A ROS-based implementation of the controller and simulation is also provided to facilitate reproducibility and future development.\footnote{
\ifANONREVIEW
\else
    \href{https://github.com/burakaksoy/deformable_manipulations}{\nolinkurl{https://github.com/burakaksoy/deformable_manipulations}}
\fi
}

\section{Related Work}
\label{sec:related_work}
\looseness=-1

\subsection{Collaborative Sheet Handling and Composite Layup}
Human-robot sheet manipulation has been investigated using force and visual feedback to coordinate motion and regulate material tension. \cite{2015kruse} combined force feedback with visual detection of slack during collaborative cloth handling. For layup, \cite{2017flixeder_layup} developed force-based cooperative handling and online motion planning.
Recent work has focused on applications in composite manufacturing. \cite{2026terreran_draping} presented a human-robot draping framework integrating human-action recognition, context reasoning, task and motion planning. \cite{2025villagrossi_planar} employed depth-based deformation estimation and dynamic role arbitration for collaborative transportation. \cite{2026ojanen_plies} compared speech commands, wrist tracking, and compliant control for transporting carbon-fiber plies. For automated layup, \cite{2024patel_layup} executed robotic roller-compaction plans to reduce uncompacted regions.
Our work focuses on coordinated robotic support during human-performed layup, accounting for both free-sheet deformation and the evolving boundary conditions introduced by attachment to the mold.

\subsection{Model-Based Sheet Control and Simulation}
Deformable-object manipulation combines analytical models, learned dynamics, and feedback, with the representation selected according to the task~\cite{2021yin}. \cite{2020mcconachiea} combined planning and local control for rope and cloth manipulation in clutter. \cite{2024luque_cloth_mpc} demonstrated predictive cloth control using a linear model with learned parameters. \cite{2024aksoy} used predictive simulation for collaborative transportation with obstacle avoidance. The present work extends to contact-intensive layup, where sheet--mold attachment requires adaptation of the robots' holding poses.
PBD~\cite{2007muller} provides a direct constraint-based representation of sheet deformation. Extended PBD (XPBD)~\cite{2016macklin} adds compliant constraints and force estimates, while small substeps improve constraint resolution~\cite{2019macklin}. We use these established methods in a dedicated sheet simulator that exposes holding-point forces, attachment states, and obstacle distances to the controller. The contribution concerns their use in support control across transportation and layup, rather than a new simulation method.

\subsection{Sheet-State Estimation and Contact Information}
Accurate information about sheet deformation and contact conditions is important for model-based manipulation. \cite{2026raei_monofold} studies monocular sim-to-real sheet manipulation with compact geometric representations, while \cite{2026ru_clothcode} learns a discrete garment representation for state estimation and action-conditioned dynamics prediction. These approaches offer complementary directions for updating the simulated sheet from observations. \cite{2026im_contact_state} investigated garment contact-state evaluation using a proxy derived from simulated cloth particles and gripper geometry.
In contrast, our framework uses an explicit mesh model without task-specific policy training or visual sheet-state estimation. 
The operator presses the material and indicates attachment through voice or GUI commands, after which the simulator supplies the updated boundary conditions. 
Automatic detection of physical attachment and detachment remains future work, and the present approach assumes sufficient agreement between the simulated and physical sheet.

\section{Problem Statement}
\label{sec:problem_statement}
\looseness=-1
We consider a human operator and $N$ robotic assistants collaboratively manipulating a deformable composite sheet in $\mathbb{R}^3$. 
Each assistant $i\in\{1,\ldots,N\}$ is represented by its end-effector position $\mathbf{p}_{f,i}\in\mathbb{R}^3$ and controlled through its Cartesian velocity $\mathbf{u}_i=\dot{\mathbf{p}}_{f,i}\in\mathbb{R}^3$. The task consists of two sequential manipulation modes: collaborative transportation and composite layup.

During collaborative transportation (Mode 1), the assistants follow a tracked body joint of the human operator (e.g., the right hand), whose position $\mathbf{p}_l\in\mathbb{R}^3$ serves as a common leader reference. Each assistant aims to maintain its initial relative displacement $\mathbf{p}_{r_0,i}=\mathbf{p}_{f,i}(0)-\mathbf{p}_l(0)$, yielding the target position
\begin{equation}
    \mathbf{p}_{t,i}=\mathbf{p}_l+\mathbf{p}_{r_0,i}.
\end{equation}
Once the sheet reaches the mold, the operator switches to composite layup (Mode 2), initially with no attached regions. As the operator progressively attaches the sheet to the mold, each assistant receives a target position constructed from a selected attached sheet particle and the undeformed sheet geometry, rather than the human leader.

For both modes, the nominal control objective is to minimize the position tracking error
\begin{equation}
    \mathbf{e}_i=\mathbf{p}_{t,i}-\mathbf{p}_{f,i},
    \label{eqn:composite_layup_err}
\end{equation}
where $\mathbf{p}_{t,i}$ is the mode-dependent target position. The nominal tracking objective is subject to the safety and manipulation constraints associated with each mode.
In Mode 1, the assistants transport the sheet while avoiding collisions between the deformable material and surrounding obstacles and preventing excessive stretching. In Mode 2, intentional sheet-mold contact is required, and the transportation obstacle-avoidance constraints are disabled. Instead, the assistants maintain sheet tautness while limiting excessive stretching and forces that could detach the material from the mold.

We assume that the operator's hand position is available through human-body tracking during transportation. During layup, the operator presses the sheet onto the mold and signals attachment. The signal updates the attached-particle set in the PBD simulation, which provides the attachment-based references and estimates the resulting sheet deformation and forces.

\section{PBD-Based Modeling of Composite Sheets}
\label{sec:modeling}
\looseness=-1
\subsection{Sheet Model}
\begin{figure}[!tp]
    \centering
    \includegraphics[width=0.9\columnwidth]{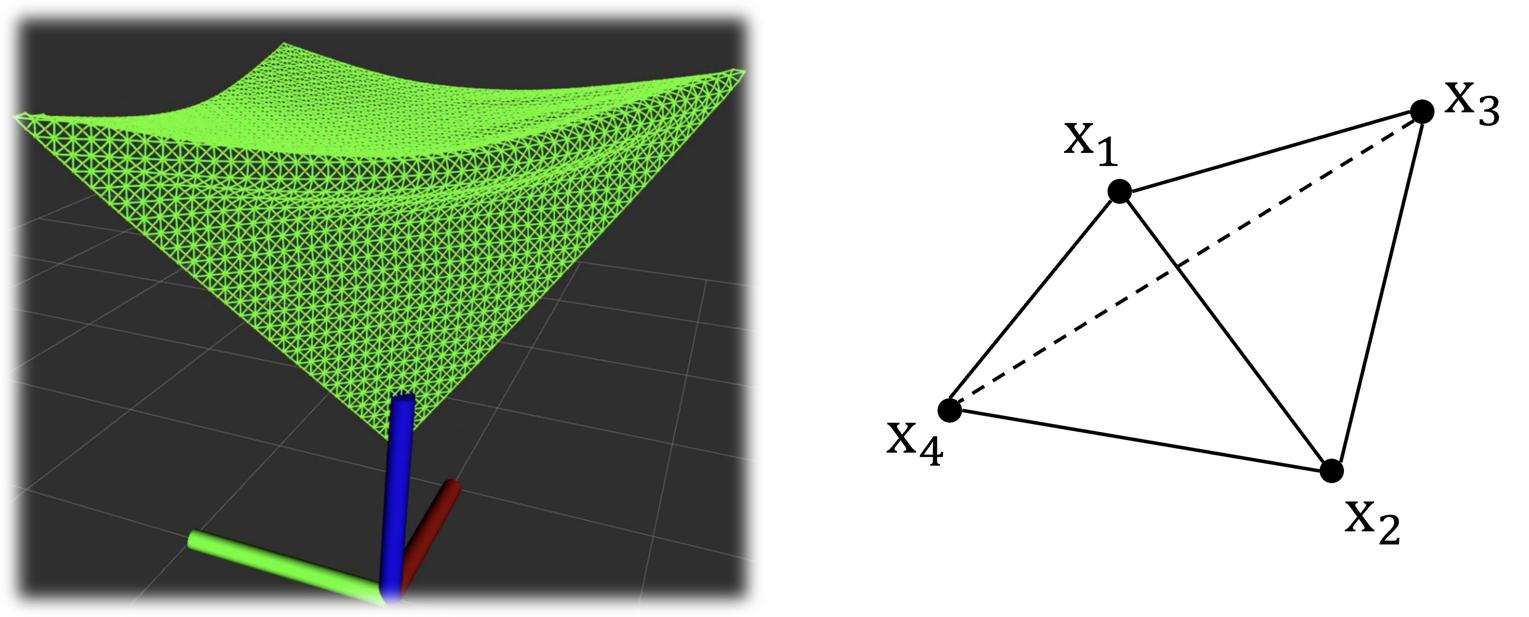}
    \caption{\textbf{Deformable sheet model.} The sheet is discretized into $N_p$ particles on a triangular mesh, with stretching (solid lines) and bending (dashed lines) distance constraints.}
    \label{fig:sheet-modeling}
\end{figure}

We represent the sheet as a triangular mesh with $N_p$ particles at its vertices. The simulation state is $\mathbf{\Gamma}=(\mathbf{x},\mathbf{v},\mathcal{A})$, where $\mathbf{x}=(\mathbf{x}_1,\ldots,\mathbf{x}_{N_p})\in\mathbb{R}^{3N_p}$ stacks particle positions, $\mathbf{v}$ stacks their velocities, and $\mathcal{A}$ denotes the set of mold-attached particles. Particle masses are computed by distributing each triangle's mass equally among its three vertices, based on its undeformed area and the sheet's areal density. Robot-held particles follow prescribed end-effector motions, while mold-attached particles remain fixed at their attachment positions. The remaining particles evolve under gravity and constraint corrections.
Stretching is modeled through distance constraints along mesh edges. To approximate bending resistance, an additional distance constraint connects the two vertices opposite the shared edge of each pair of adjacent triangles (Fig.~\ref{fig:sheet-modeling}). Both constraint types take the form
\begin{equation}
    C_c(\mathbf{x})=\|\mathbf{x}_a-\mathbf{x}_b\|-\ell_c^0,
    \label{eq:sheet_distance_constraint}
\end{equation}
where $\ell_c^0$ is the corresponding distance in the undeformed configuration. Separate compliances $\alpha_{\mathrm{s}}$ and $\alpha_{\mathrm{b}}$ govern stretching and bending responses. This lightweight representation approximates sheet deformation without explicitly modeling the anisotropic constitutive behavior of composite materials.

\subsection{Simulation Updates}
Our implementation in ROS uses XPBD~\cite{2016macklin} with small substeps~\cite{2019macklin}. Each simulation interval $\Delta t$ is divided into substeps of duration $h$. At each substep, constraint multipliers are initialized to zero, particle positions are predicted from their current velocities and gravity, and contact, stretching, and bending constraints are sequentially projected. For a distance constraint involving at least one free particle, the multiplier update is
\begin{equation}
    \Delta\lambda_c=-\frac{C_c+\widetilde{\alpha}_c\lambda_c}
    {w_a+w_b+\widetilde{\alpha}_c},
    \qquad \widetilde{\alpha}_c=\alpha_c/h^2,
    \label{eq:sheet_xpbd_update}
\end{equation}
where $w_a$ and $w_b$ are the particle inverse masses, with zero inverse mass assigned to kinematically constrained particles during constraint projection. The solver accumulates $\lambda_c\leftarrow\lambda_c+\Delta\lambda_c$, and applies $\Delta\mathbf{x}_i=w_i\nabla_{\mathbf{x}_i}C_c\,\Delta\lambda_c$ to free particles. Robot-held and mold-attached particles retain their prescribed positions. Velocities are reconstructed from the corrected displacements, followed by global damping and contact velocity corrections.

\subsection{Force Feedback and Mold Attachment}
XPBD provides estimates of internal constraint forces from the accumulated stretching and bending multipliers~\cite{2016macklin}. For each particle, the estimated force is
\begin{equation}
    \mathbf{F}_i=\sum_{c\ni i}\frac{\lambda_c}{h^2}\nabla_{\mathbf{x}_i}C_c,
    \label{eq:sheet_particle_force}
\end{equation}
where the sum uses the last substep's stretch and bend multipliers, with the sign of the force acting on vertex $i$. 
Gravity and contact affect the configuration but do not enter the sum directly. 
We sum $\mathbf{F}_i$ over each robot's holding patch $\mathcal{H}_j$ to obtain $\mathbf{F}_{H_j}$. The forces at attached particles give the loads for the detachment barrier. The signed distance field~\cite{discregrid} supplies mold projections and clearance estimates at free vertices.

The model is a hybrid dynamical system, with continuous deformation dynamics and discrete changes in attachment conditions. Between attachment events the solver advances $(\mathbf{x},\mathbf{v})$ with $\mathcal{A}$ fixed. A command selects vertices near both the indicated hand and the mold. Let $\mathcal{S}$ and $\mathcal{R}$ denote the vertices attached and released in an update. With $-$ and $+$ denoting the states before and after the event,
\begin{equation}
  \mathcal{A}^{+}=(\mathcal{A}^{-}\cup\mathcal{S})\setminus\mathcal{R},
  \qquad \mathcal{A}(0)=\varnothing .
  \label{eq:attach_update}
\end{equation}
Newly attached vertices move to their mold projections with zero velocity. A release command by operator (e.g. to remove wrinkle) or an estimated upward force $F_{s,z}>F_{\rm rel}$ frees vertex $s$. Thus the next force estimate can change abruptly even with stationary robot grips. This per-vertex rule approximates release at a fixed mesh resolution. 
These updates implicitly track the attachment boundary, which crosses mesh edges with one endpoint in $\mathcal{A}$. Each assistant selects its reference directly from $\mathcal{A}$ using~\eqref{eqn:composite_layup_anchor_selection}, without tracing a contour or sensing physical adhesion.

\section{Controller Design}
\label{sec:composite_layup_controller_design}
\looseness=-1
\subsection{Position Error in Collaborative Transportation Mode}
During collaborative transportation, the robotic assistants follow the human operator while maintaining their initial relative positions with respect to a tracked body joint. Following the formulation in~\cite{aksoy2025-thesis}, the desired relative displacement for each assistant $i$ is defined by its initial configuration, $\mathbf{p}_{r_0,i}=\mathbf{p}_{f,i}(0)-\mathbf{p}_l(0)$. Accordingly, the position tracking error defined in~\eqref{eqn:composite_layup_err} becomes
\begin{equation}
    \mathbf{e}_i =
    \bigl(\mathbf{p}_l(t)-\mathbf{p}_{f,i}(t)\bigr)
    -\bigl(\mathbf{p}_l(0)-\mathbf{p}_{f,i}(0)\bigr).
\end{equation}

\subsection{Position Error in Layup Mode}
\label{subsec:composite_layup_pose_error_calculation}

\begin{figure}[!t]
    \centering
    \includegraphics[width=\columnwidth]{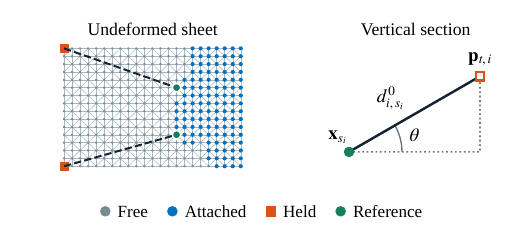}
    \caption{Example reference selection on the undeformed mesh for a simulated attachment (left). The two grips select different references. The vertical section (right) shows the lifted target for one grip.}
    \label{fig:anchor-geometry}
\end{figure}

After the mode switch, the controller waits for the first attachment before moving the grippers. We use the undeformed mesh to measure how much sheet separates a grip from each attachment (Fig.~\ref{fig:anchor-geometry}). A folded sheet can bring distant material points close in space, making their current spatial separation misleading.
Let $\mathbf{q}_{H_i}^0\in\mathbb{R}^2$ denote the undeformed planar coordinates of assistant $i$'s holding point, and let $\mathbf{q}_s^0\in\mathbb{R}^2$ denote those of an attached particle $s\in\mathcal{A}$. The corresponding undeformed distance is
\begin{equation}
    d_{i,s}^0 =
    \left\|\mathbf{q}_{H_i}^0-\mathbf{q}_s^0\right\|_2.
\end{equation}
For each assistant, the reference particle is selected as
\begin{equation}
    s_i\in\arg\min_{s\in\mathcal{A}} d_{i,s}^0,
    \label{eqn:composite_layup_anchor_selection}
\end{equation}
retaining the current minimizer on ties. A closer attachment or release of the reference triggers reassignment. If several minimizers remain, any one suffices. If $\mathcal A$ becomes empty, the grippers stop.
Given the selected attachment position $\mathbf{x}_{s_i}$ and the end-effector position $\mathbf{p}_{f,i}$, the horizontal direction from the attachment to the end-effector is
\begin{equation}
    \widehat{\mathbf{d}}_i =
    \frac{
    \begin{bmatrix}
        p_{f,i,x}-x_{s_i,x}\\
        p_{f,i,y}-x_{s_i,y}
    \end{bmatrix}}
    {\sqrt{
        (p_{f,i,x}-x_{s_i,x})^2+
        (p_{f,i,y}-x_{s_i,y})^2
    }}.
\end{equation}
The desired holding position is then constructed by extending the undeformed anchor-to-holding-point distance $d_{i,s_i}^0$ along this direction and lifting it by a prescribed angle $\theta$ above the horizontal plane:
\begin{equation}
    \mathbf{p}_{t,i} =
    \mathbf{x}_{s_i}
    +d_{i,s_i}^0
    \begin{bmatrix}
        \cos\theta\,\widehat{\mathbf{d}}_i\\
        \sin\theta
    \end{bmatrix},
    \label{eqn:lifted_target_pose}
\end{equation}
where $\theta$ is a configurable lifting angle. This construction preserves the undeformed distance between the reference attachment and the holding point while elevating the remaining sheet above the mold, promoting tautness and reducing slack. 
The position tracking error is then calculated using~\eqref{eqn:composite_layup_err}, with the target $\mathbf{p}_{t,i}$ updated as the attachment configuration evolves. 

\subsection{Nominal Controller}
For both manipulation modes, the nominal controller drives each assistant toward its corresponding target position. A proportional velocity controller is defined as
\begin{equation}
    \mathbf{u}_{\mathrm{nom},i}
    =k_p\mathbf{e}_i
    =k_p\left(\mathbf{p}_{t,i}-\mathbf{p}_{f,i}\right),
    \label{eqn:composite_layup_nom_controller}
\end{equation}
where $k_p>0$ is the position tracking gain, and $\mathbf{p}_{t,i}$ is determined by the human leader during transportation or by the attachment-based target construction during layup.


\subsection{Control Barrier Functions}
\label{sec:composite_layup_controller_design:cbf}
The nominal controller does not explicitly account for manipulation safety. 
We use the CBF condition $\dot h\geq-\alpha(h)$~\cite{2019ames} as a local control objective, with $\alpha$ increasing and $\alpha(0)=0$. Since the deformable sheet dynamics are nonlinear, a first-order model of a scalar barrier is
\begin{equation}
 \dot h \simeq b_h+\mathbf J_h\mathbf u,\qquad
 \mathbf u=[\mathbf u_1^\top,\ldots,\mathbf u_N^\top]^\top .
 \label{eq:barrier_drift}
\end{equation}
Here $b_h$ is the rate with the grips stationary. Our controller neglects this term, a quasi-static approximation most plausible during slow motion after the sheet has settled. Gravity, residual motion and manual pressing can invalidate it. Moreover, \eqref{eq:attach_update} can change $h$ discontinuously. After an update, a negative $h$ calls for recovery at the next solve. The rate condition cannot prevent a jump or guarantee physical constraint satisfaction.

\subsubsection{Collision Avoidance}
For each obstacle $k$, let $f_k(\mathbf{\Gamma})$ denote its minimum distance to the simulated sheet. The collision-avoidance CBF is defined as
\begin{equation}
    h_k^\mathrm{coll}(\mathbf{\Gamma})
    =f_k(\mathbf{\Gamma})-d^\mathrm{safe},
    \label{eqn:composite_layup_h_coll_avoid}
\end{equation}
where $d^\mathrm{safe}$ is the prescribed clearance offset. Following~\cite{2025aksoy,2023he}, the rate of change of the distance is approximated by
$\dot{f}_k\approx\mathbf{J}_k^\mathrm{coll}(\mathbf{\Gamma})\mathbf{u}$, yielding
\begin{equation}
    \mathbf{J}_k^\mathrm{coll}(\mathbf{\Gamma})\mathbf{u}
    \geq
    -\alpha_\mathrm{coll}
    \bigl(h_k^\mathrm{coll}(\mathbf{\Gamma})\bigr),
    \label{eqn:composite_layup_lin_constraint_coll_avoidance}
\end{equation}
where $\mathbf{J}_k^\mathrm{coll}\in\mathbb{R}^{1\times3N}$ relates robot holding-point motions to the obstacle distance.
\begin{figure}[!t]
    \centering
    \includegraphics[width=0.65\columnwidth]{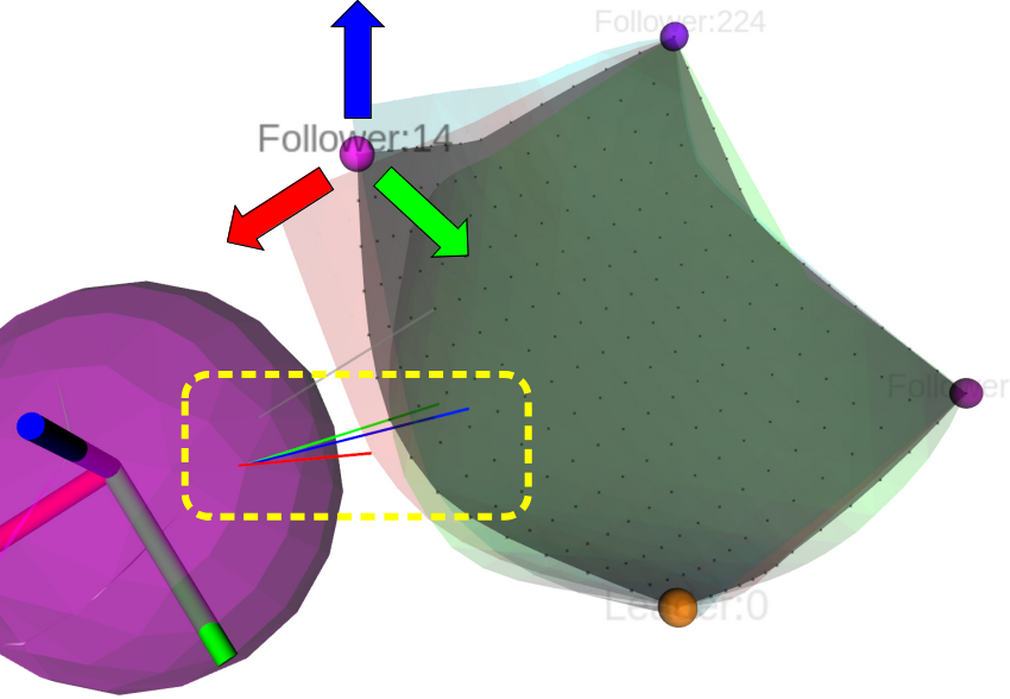}
    \caption{\textbf{Auxiliary sheet states for Jacobian estimation.} Three parallel PBD simulations independently perturb a single holding point by $\delta_a$ along the $x$ (red), $y$ (green), and $z$ (blue) axes. The resulting configurations are used to estimate the Jacobians of obstacle distances and sheet stresses.}
    \label{fig:aux-sheet-example}
\end{figure}
The Jacobian is computed through finite differences using a nominal PBD simulation and $3N$ auxiliary simulations, each perturbing one holding point along a Cartesian axis (Fig.~\ref{fig:aux-sheet-example}). For example, its entry corresponding to axis $a$ of assistant $j$ is approximated as
\begin{equation}
    J_{k,j,a}^\mathrm{coll}
    \approx
    \frac{
    f_k(\mathbf{\Gamma}^{j,a})-
    f_k(\mathbf{\Gamma})
    }{\delta_a},
\end{equation}
where $\mathbf{\Gamma}^{j,a}$ is the simulated state resulting from perturbing holding point $j$ by $\delta_a$ along axis $a\in\{x,y,z\}$. Each obstacle introduces a separate constraint, allowing the controller to account for multiple nearby obstacles simultaneously. 

\subsubsection{Holding-Force Regulation}
Collision avoidance alone does not prevent excessive sheet deformation or loading at the robot holding points. We therefore extend the force-based CBF formulation of~\cite{2025aksoy} to regulate the model-estimated forces on the composite sheet.
For both of the modes, let $\mathbf{F}_H\in\mathbb R^{3N}$ stack the filtered Cartesian holding forces at the assistants. For componentwise limits $\mathbf{F}_H^{\max}\succ\mathbf{F}_H^{\mathrm{margin}}\succcurlyeq\mathbf{0}$, define
\begin{equation}
    \mathbf{h}^\mathrm{hold}(\mathbf{\Gamma})
    =
    (\mathbf{F}_H^\mathrm{max}
    -\mathbf{F}_H^\mathrm{margin})^{\odot 2}
    -\mathbf{F}_H(\mathbf{\Gamma})^{\odot 2},
    \label{eqn:composite_layup_h_overstress_avoid_general}
\end{equation}
where the superscript $\odot 2$ denotes elementwise squaring. Approximating the force rates as
$\dot{\mathbf{F}}_H\approx\mathbf{J}^\mathrm{hold}(\mathbf{\Gamma})\mathbf{u}$, the corresponding CBF constraints become
\begin{equation}
    -2\mathbf{F}_H(\mathbf{\Gamma})
    \odot
    \bigl(\mathbf{J}^\mathrm{hold}(\mathbf{\Gamma})\mathbf{u}\bigr)
    \succcurlyeq
    -\alpha_\mathrm{hold}
    \bigl(\mathbf{h}^\mathrm{hold}(\mathbf{\Gamma})\bigr),
    \label{eqn:composite_layup_lin_constraint_stress_avoidance}
\end{equation}
where $\odot$ and $\succcurlyeq$ are componentwise multiplication and inequality. $\mathbf{J}^\mathrm{hold}\in\mathbb{R}^{3N\times3N}$ maps holding-point motions to changes in the estimated forces and is computed through the same auxiliary simulations used for collision avoidance.

\subsubsection{Detachment Avoidance}
During layup, an additional constraint limits forces that could detach the sheet from the mold. Let $\mathbf{F}_A(\mathbf{\Gamma})\in\mathbb{R}^{m}$ contain the selected force components at mold-attached particles, where $m$ depends on the current attachment configuration. Analogously, we define
\begin{equation}
    \mathbf{h}^\mathrm{detach}(\mathbf{\Gamma})
    =
    (\mathbf{F}_A^\mathrm{max}
    -\mathbf{F}_A^\mathrm{margin})^{\odot 2}
    -\mathbf{F}_A(\mathbf{\Gamma})^{\odot 2},
\end{equation}
which yields the detachment-avoidance constraints
\begin{equation}
    -2\mathbf{F}_A(\mathbf{\Gamma})
    \odot
    \bigl(\mathbf{J}^\mathrm{detach}(\mathbf{\Gamma})\mathbf{u}\bigr)
    \succcurlyeq
    -\alpha_\mathrm{detach}
    \bigl(\mathbf{h}^\mathrm{detach}(\mathbf{\Gamma})\bigr),
    \label{eqn:composite_layup_lin_constraint_unsticking_avoidance}
\end{equation}
where each row of $\mathbf J^\mathrm{detach}\in\mathbb R^{m\times3N}$ refers to one vertex and force component. We remove rows for released vertices and compute finite differences only for vertices attached at the same position in all simulations. We require $\mathbf F_A^{\max}\succ\mathbf F_A^{\rm margin}\succcurlyeq\mathbf 0$ and select the upward components $F_{s,z}>0$.

\begin{figure}[!t]
    \centering
    \begin{tikzpicture}[x=1cm,y=1cm,
        block/.style={draw=black!75,thin,minimum height=8.1mm,
          text width=29mm,align=center,inner sep=1.4pt,font=\footnotesize},
        patharrow/.style={-{Stealth[length=1.6mm]},semithick,black!80},
        note/.style={font=\footnotesize,inner sep=.4pt,fill=white}]
        \node[block] (op) at (0,2.76) {\textbf{Operator}\\Wrist and commands};
        \node[block,fill=blue!4] (sim) at (4.10,2.76) {\textbf{XPBD simulations}\\Nominal $+$ $3N$ copies};
        \node[block] (ref) at (0,1.38) {\textbf{Grip targets}\\Hand or attachment};
        \node[block,fill=blue!4] (fd) at (4.10,1.38) {\textbf{Finite differences}\\Forces and clearance};
        \node[block,fill=orange!8] (qp) at (0,0) {\textbf{Velocity QP}\\Mode-dependent rows};
        \node[block] (robots) at (4.10,0) {\textbf{Mobile robots}\\Arm and base motion};
        \draw[patharrow] (op)--(sim);
        \draw[patharrow] (op)--(ref);
        \draw[patharrow] (sim)--(fd);
        \draw[patharrow] (sim.south west)--node[note] {$\mathcal A$} (ref.north east);
        \draw[patharrow] (ref)--node[note,right] {$\mathbf u_{\rm nom}$} (qp);
        \draw[patharrow] (fd.south west)--node[note] {$h,\mathbf J$} (qp.north east);
        \draw[patharrow] (qp)--node[note,above] {$\mathbf u$} (robots);
        \draw[patharrow] (robots.east)--++(.36,0) |- (sim.east);
        \node[font=\footnotesize,rotate=90] at (6.24,1.38) {Grip positions};
    \end{tikzpicture}
    \caption{Control architecture. The nominal sheet and the three Cartesian perturbations per grip share attachment updates. The operator leads motion in transport and modifies the attachment set in layup.}
    \label{fig:control-architecture}
\end{figure}
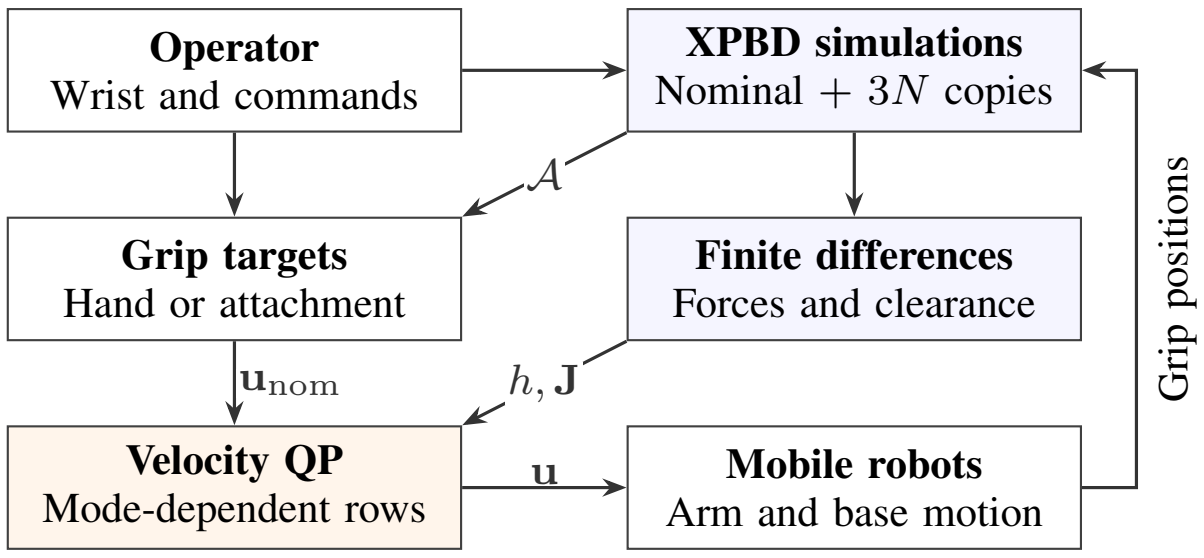


\subsection{QP-Based Controller}
We project the nominal velocities onto the linearized constraints using a quadratic program (QP). Let $\mathbf{u}_{\mathrm{nom}}\in\mathbb{R}^{3N}$ denote the concatenated nominal velocities, $\boldsymbol{\gamma}\in\mathbb{R}_{>0}^{3N}$ the corresponding weighting coefficients,
$\mathbf{h}^{\mathrm{coll}}$ stack the collision barrier values for the considered obstacles, and $\mathbf{J}^{\mathrm{coll}}$ stack their corresponding Jacobians. 
The controller is formulated as
\begin{equation}
\begin{aligned}
    \min_{\mathbf{u}}\quad
    &\frac{1}{2}
    \left\|\boldsymbol{\gamma}\odot
    (\mathbf{u}-\mathbf{u}_{\mathrm{nom}})\right\|_2^2\\
    \mathrm{s.t.}\quad
    &\mathbf{J}^{\mathrm{coll}}\mathbf{u}
    \succcurlyeq
    -\alpha_{\mathrm{coll}}(\mathbf{h}^{\mathrm{coll}}),\\
    &-2\mathbf{F}_H
    \odot
    \bigl(\mathbf{J}^\mathrm{hold}\mathbf{u}\bigr)
    \succcurlyeq
    -\alpha_\mathrm{hold}
    \bigl(\mathbf{h}^\mathrm{hold}\bigr),\\
    &-2\mathbf{F}_A
    \odot
    \bigl(\mathbf{J}^\mathrm{detach}\mathbf{u}\bigr)
    \succcurlyeq
    -\alpha_\mathrm{detach}
    \bigl(\mathbf{h}^\mathrm{detach}\bigr),\\
    &-\mathbf{u}_{\max}
    \preccurlyeq\mathbf{u}
    \preccurlyeq\mathbf{u}_{\max}.
\end{aligned}
\label{eqn:composite_layup_qp_controller}
\end{equation}
Collision rows apply only in transport and detachment rows only in layup. We first solve~\eqref{eqn:composite_layup_qp_controller} with hard constraints. If the solver reports infeasibility, we replace each recovery row $\mathbf a_j^\top\mathbf u\ge b_j$ with $b_j>0$ by $\mathbf a_j^\top\mathbf u\ge(1-s_j)b_j$, $0\le s_j\le1$, and add $10^4\|\mathbf s\|_2^2/2$ to the cost. All other constraints remain hard. Zero velocity with $\mathbf s=\mathbf1$ is then feasible. On stale inputs or solver failure, we command zero velocity and retry next cycle.
The overall control architecture is summarized in Fig.~\ref{fig:control-architecture}. 

\subsection{Selection of \texorpdfstring{$\alpha$}{α} Functions}
For collision avoidance, we select
\begin{equation}
    \alpha_{\mathrm{coll}}(h)=
    \begin{cases}
        c_1^{\mathrm{coll}}h,
        & h<0,\\[2pt]
        \displaystyle
        \frac{c_2^{\mathrm{coll}}h}
        {d^{\mathrm{free}}-d^{\mathrm{safe}}-h},
        & 0\leq h<d^{\mathrm{free}}-d^{\mathrm{safe}},
    \end{cases}
    \label{eqn:composite_layup_dlo-alpha-func-coll}
\end{equation}
where $d^{\mathrm{free}}>d^{\mathrm{safe}}$ is the distance at which we drop the collision row, 
and $c_1^{\mathrm{coll}},c_2^{\mathrm{coll}}>0$ are tuning parameters. 
For holding force regulation and detachment avoidance, we use
\begin{equation}
    \alpha_{q,r}(h)=
    \begin{cases}
        c_{1,q,r}h,
        & h<0,\\[2pt]
        \displaystyle
        \frac{c_{2,q,r}h}{T_{q,r}-h},
        & 0\leq h<T_{q,r},
    \end{cases}
    \label{eqn:composite_layup_dlo-alpha-func-stress}
\end{equation}
where $T_{q,r}=(F_{q,r}^{\max}-F_{q,r}^{\mathrm{margin}})^2$, $q\in\{\mathrm{hold},\mathrm{detach}\}$, $r$ indexes the corresponding force component, and
$F_{q,r}$ denotes a component of $\mathbf{F}_H$ for holding force regulation or $\mathbf{F}_A$ for detachment avoidance. 
With gains $c_{1,q,r},c_{2,q,r}>0$, both functions limit motion toward the boundary as $h$ decreases to zero and request recovery for $h<0$. Zero force imposes no restriction.

\begin{figure*}[!t]
        \centering
        \begin{subfigure}[b]{0.51\textwidth}
            \centering
            \includegraphics[width=\linewidth]{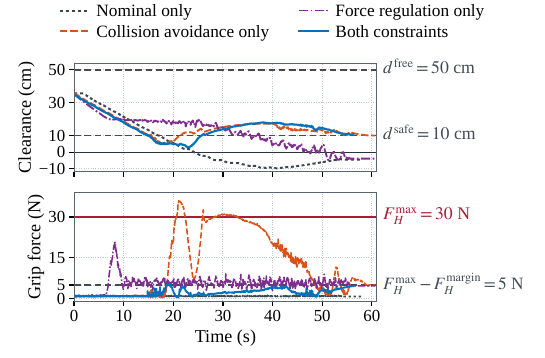}
            \caption{Minimum sheet--mold clearance and largest absolute unfiltered holding-force component across both grippers.}
            \label{fig:composite_layup_transportation_comparison}
        \end{subfigure}\hfill
        \begin{subfigure}[b]{0.475\textwidth}
            \centering
            \begin{subfigure}[b]{0.4932\columnwidth}
                \includegraphics[width=1.0\textwidth]{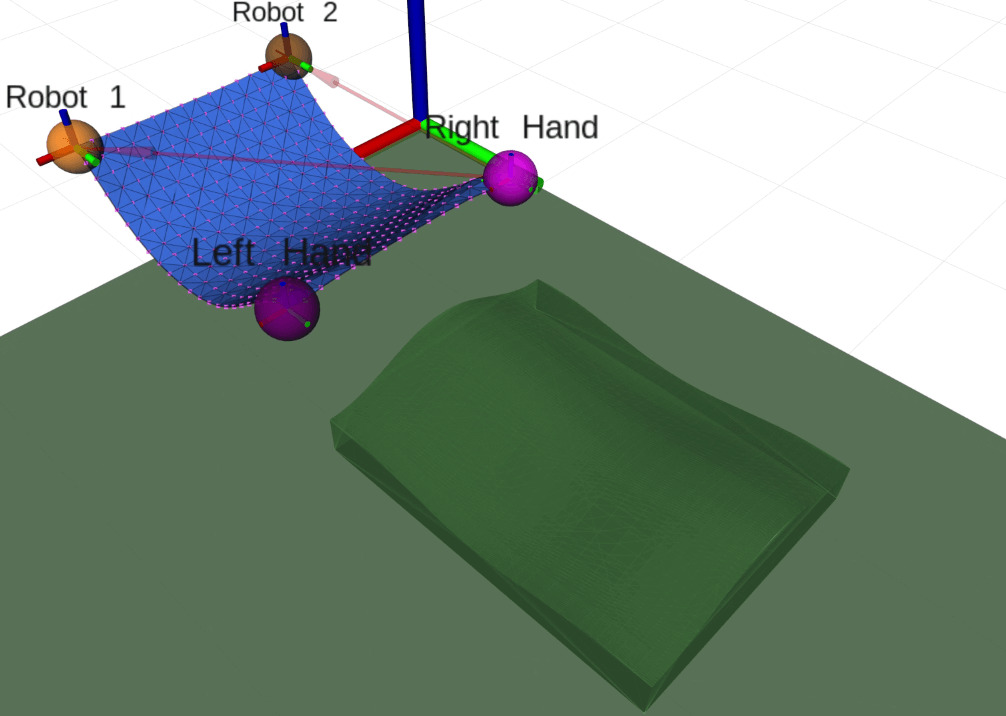}
            \end{subfigure}
            \begin{subfigure}[b]{0.4932\columnwidth}
                \includegraphics[width=1.0\textwidth]{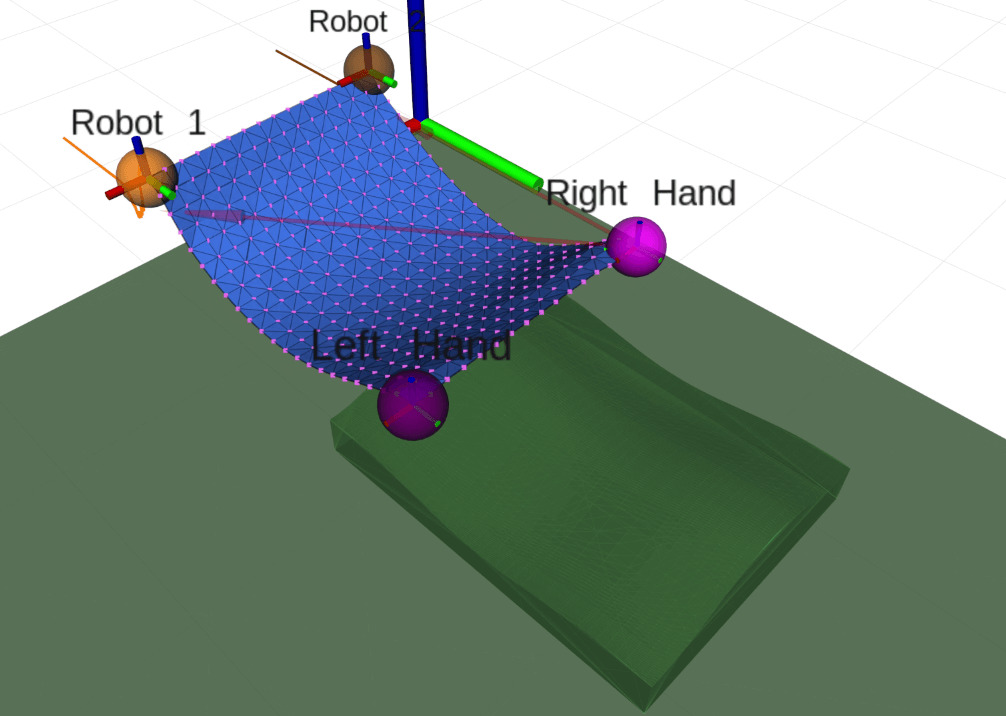}
            \end{subfigure}
            \begin{subfigure}[b]{0.4932\columnwidth}
                \includegraphics[width=1.0\textwidth]{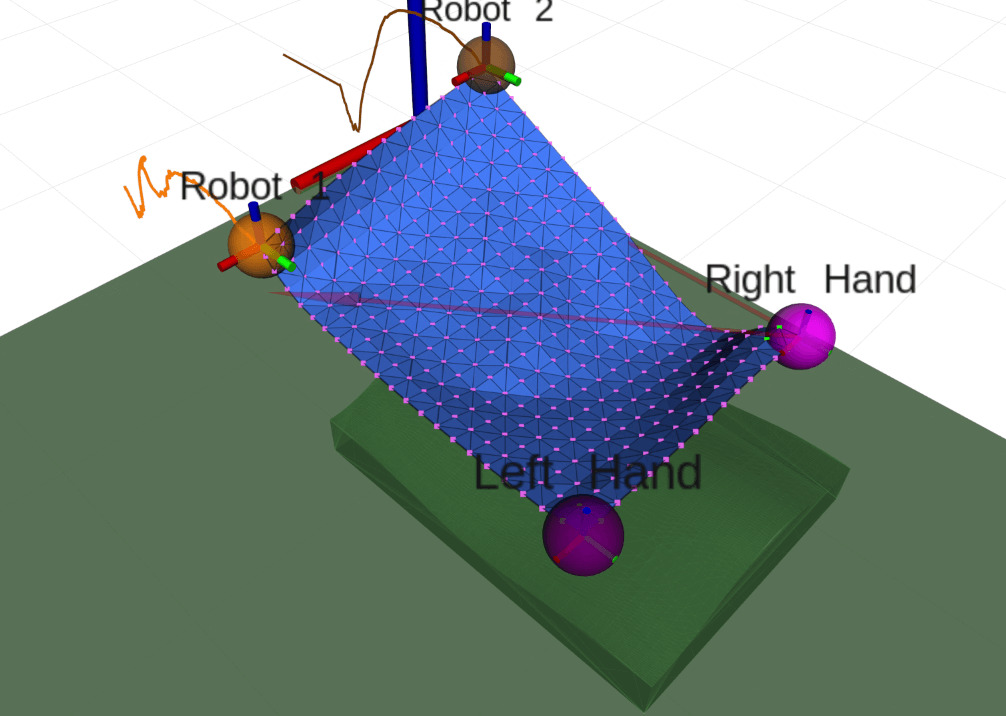}
            \end{subfigure}
            \begin{subfigure}[b]{0.4932\columnwidth}
                \includegraphics[width=1.0\textwidth]{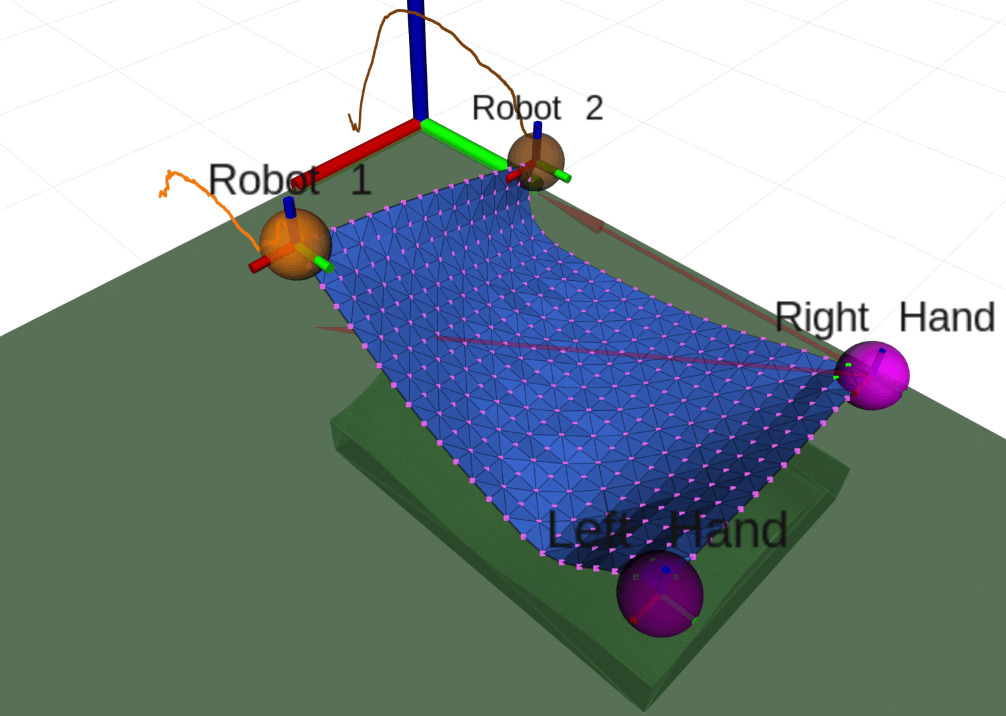}
            \end{subfigure}
            \caption{With both constraints, the robots lift the sheet over the mandrel as the operator advances.}
            \label{fig:composite_layup_transportation_mode_case4_snapshots}
        \end{subfigure}
    \caption{Simulated transportation under four control strategies.}
\end{figure*}

\section{Results}
\label{sec:results}
\looseness=-1
We evaluate obstacle and overstress avoidance during transport and attachment retention during layup using the settings in Table~\ref{tab:settings}.\footnote{See the supplementary video at \url{https://youtu.be/c2BzJ2Y9vks}.}
\begin{table}[!ht]
\centering
\caption{Controller settings}
\label{tab:settings}
\footnotesize
\renewcommand{\arraystretch}{1.12}
\begin{tabular*}{\columnwidth}{@{\extracolsep{\fill}}ll@{}}
\toprule
Parameter & Value \\
\midrule
$\theta$, $\delta_a$ (all axes), $k_p$ & $30^\circ$, $0.10$~m, $10$~s$^{-1}$\\
$(c_1,c_2)$, clearance and force (SI) & $(1,0.26)$ and $(40,1.4)$\\
$F_H^{\max}$, $F_A^{\max}=F_{\rm rel}$ & $30$~N, $10$~N\\
$\boldsymbol\gamma$ per robot, $v_{\max}$ & $(1,1,0.1)$, $0.20$~m/s\\
QP bound $u_{\max,j}$ & $3v_{\max}$\\
$3$ base and $6$ arm rates & $P(J_i^\top J_i+W_i)^{-1}J_i^\top\boldsymbol\nu_i$\\
\bottomrule
\end{tabular*}
\vspace{-0.3cm}
\end{table}

\subsection{Simulation}
Two robots held a short edge of a $1.0\times1.5$~m sheet modeled with $15$ particles/m, density $0.1$~kg/m$^2$, and stretching and bending compliances of $10^{-4}$ and $10^{-2}$~m/N.
For force regulations, $F^{\max}-F^{\rm margin}=5$~N leaves room for recovery before reaching the limit. The controller low-pass filters the forces with weight $0.1$ on the new sample to attenuate spikes. A vertex releases when its upward load exceeds $10$~N.
During layup, the QP regulated both holding and attachment forces while the simulator applied the release rule.
    \begin{figure*}[!t]
        \centering
        \includegraphics[width=0.23\textwidth]{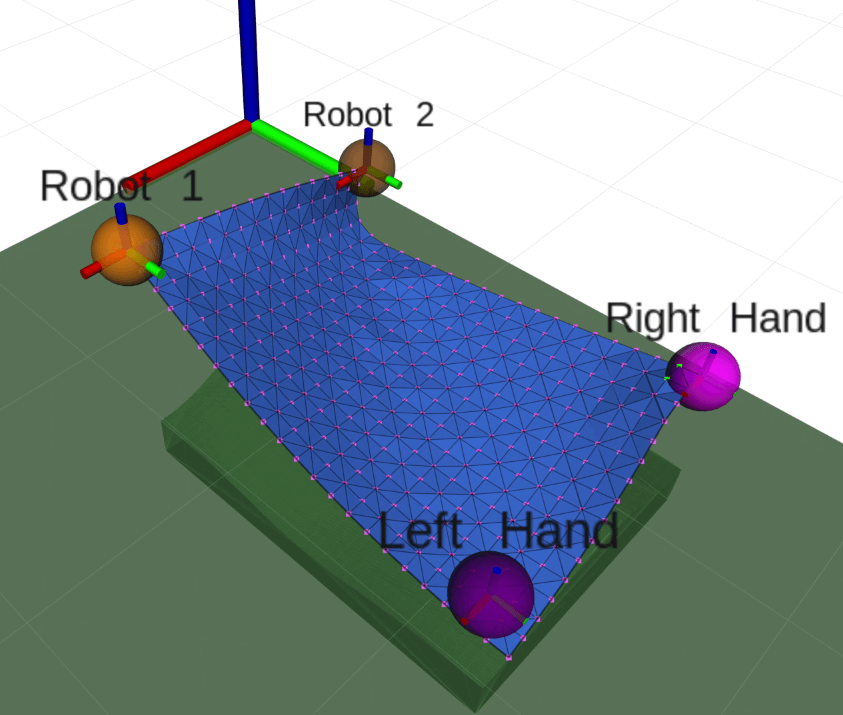}\hfill
        \includegraphics[width=0.23\textwidth]{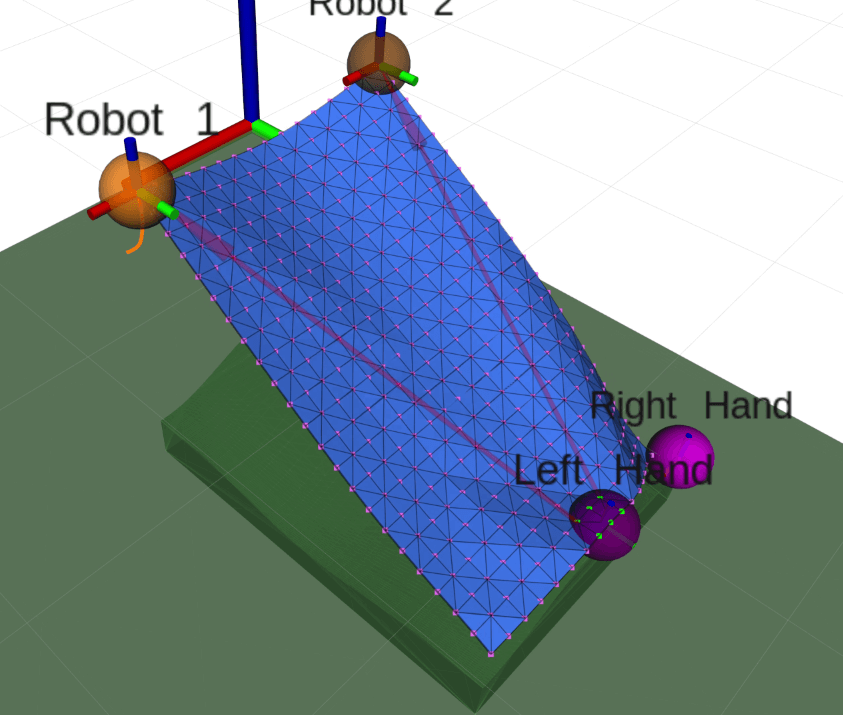}\hfill
        \includegraphics[width=0.23\textwidth]{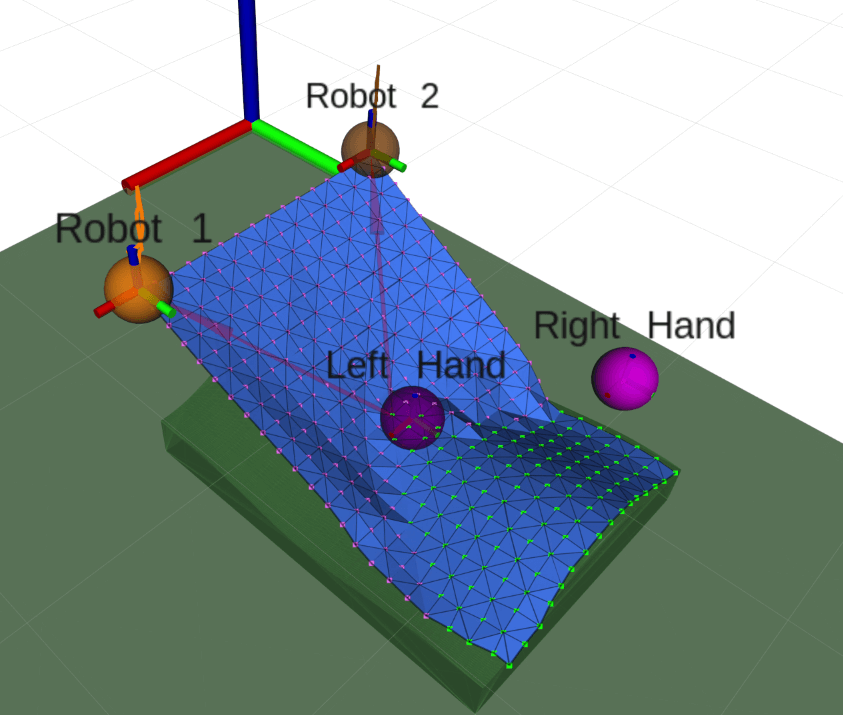}\hfill
        \includegraphics[width=0.23\textwidth]{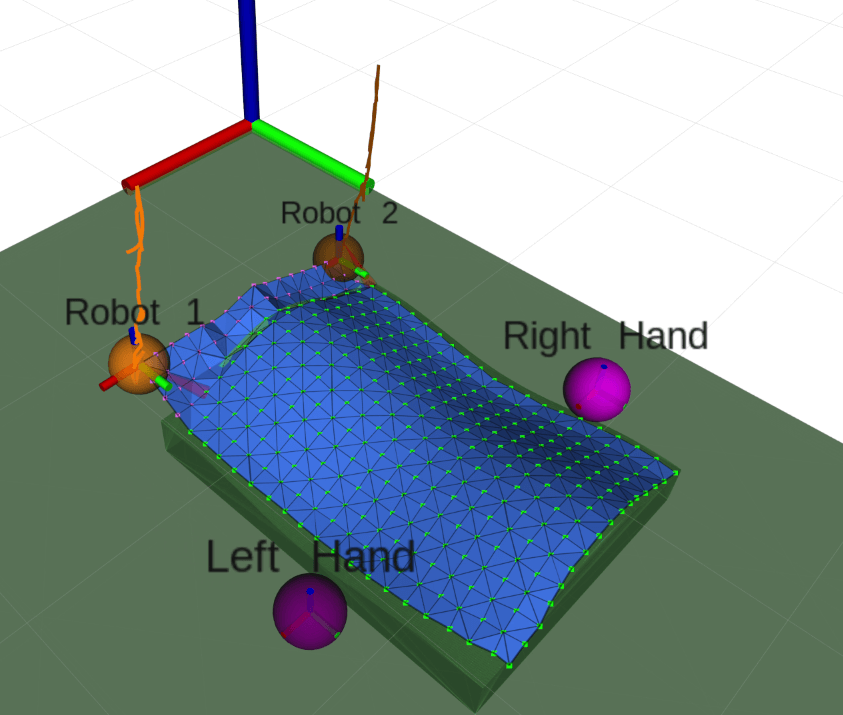}
        \caption{Simulated layup. The robots reposition the free edge as the operator presses successive patches onto the mandrel.}
        \label{fig:composite_layup_layup_mode_snapshots}
        \vspace{-0.3cm}
    \end{figure*}
    \begin{figure*}[!t]
        \centering
        \includegraphics[width=0.94\textwidth]{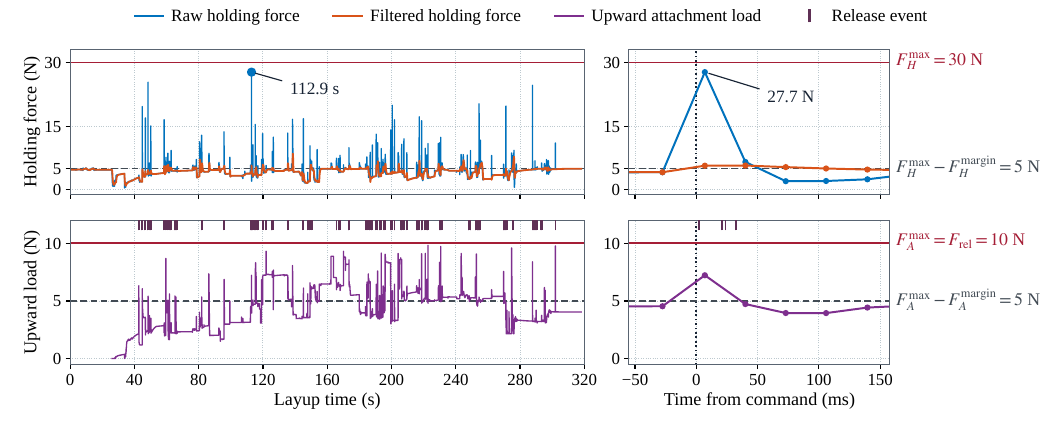}
        \caption{Simulated layup and detail of the command at $112.9$~s. The top panels show the largest absolute holding-force component before and after filtering. The bottom panels show the largest upward load among particles still attached. Each tick marks a logged release of one or more particles.}
        \label{fig:composite_layup_layup_mode_plots}
    \end{figure*}
    \subsubsection{Transportation Mode}
    At $0.03$~m/s along $+y$, nominal and force-only control both allowed contact (Fig.~\ref{fig:composite_layup_transportation_comparison}). Collision avoidance alone avoided contact but raised the peak holding force to $36.1$~N. With both constraints, the grippers rose above their nominal paths (Fig.~\ref{fig:composite_layup_transportation_mode_case4_snapshots}). Clearance fell below $d^{\rm safe}=10$~cm but stayed positive. The raw force peaked at $5.5$~N and the filtered force stayed below $5$~N.

    \subsubsection{Composite Layup Mode}
    The robots repositioned the free edge as the operator pressed each patch into place (Fig.~\ref{fig:composite_layup_layup_mode_snapshots}).
    Snapping a patch onto the mold can stretch the sheet before the grippers move. 
    For example, at $112.9$~s, the largest raw holding-force spike reached $27.7$~N, below $F_H^{\max}$, and fell below $5$~N within $0.07$~s (Fig.~\ref{fig:composite_layup_layup_mode_plots}). Five new vertices released, while all $82$ prior attachments held. The simulator checks for release every $3$~ms. The $30$~Hz trace shows only surviving attachments, so it can omit the triggering peaks.
    Of the $325$ vertices that held until the next attachment command, $310$ ($95\%$) stayed attached through completion. All $15$ that later detached were reattached.
    \begin{figure*}[!t]
        \centering
        \begin{subfigure}[t]{\textwidth}
            \centering
            \includegraphics[width=0.94\textwidth]{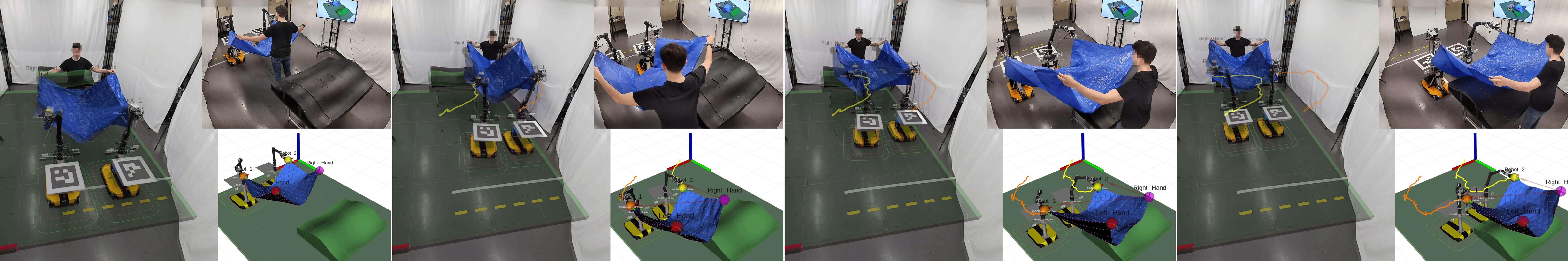}
            \caption{Operator-guided sheet transportation around the mandrel.}
        \end{subfigure}

        \begin{subfigure}[t]{\textwidth}
            \centering
            \includegraphics[width=0.94\textwidth]{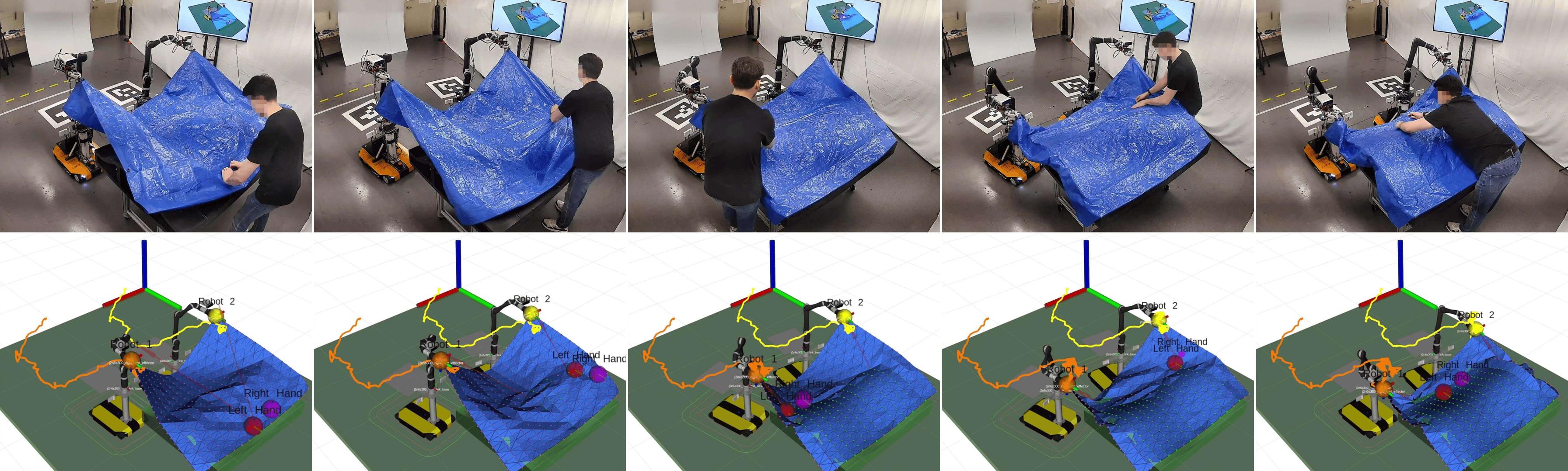}
            \caption{Operator-guided layup with robotic support of the unattached sheet.}
        \end{subfigure}

        \caption{Physical demonstration. The accompanying simulations show the sheet configuration estimated from the gripper positions and operator commands.}
        \label{fig:composite_layup_real_world_snapshots}
    \end{figure*}

\begin{figure*}[!t]
    \centering
    \includegraphics[width=0.94\textwidth]{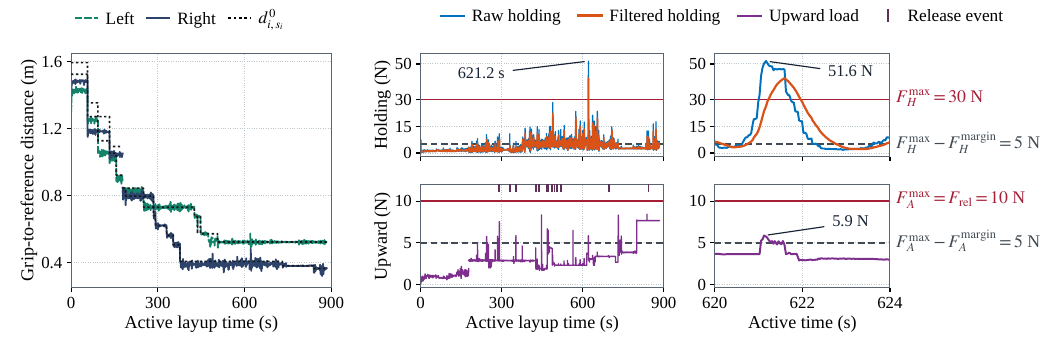}
    \caption{Physical layup. Left, measured grip-to-reference distances and targets $d^0_{i,s_i}$ (dotted). Center and right, gripper forces from the recorded sheet state, simulated upward loads and releases over the active trial and at the largest transient (conventions as in Fig.~\ref{fig:composite_layup_layup_mode_plots}).}
    \label{fig:active-layup}
\end{figure*}

    \subsubsection{Layup Ablation}
    We tested whether the detachment CBF helps keep the sheet attached to the mold. From $13$ states spaced $20$~s apart in one simulated layup, we replayed the next $15$~s of attachment commands in closed loop. We used the recorded rate and rates $20\%$ slower and faster to vary the time available to relieve tension between presses.
    \begin{table}[!ht]
    \centering
    \caption{Layup outcomes across 39 matched runs per controller}
    \label{tab:ablation}
    \footnotesize
    \setlength{\tabcolsep}{2pt}
    \renewcommand{\arraystretch}{1.08}
    \begin{tabular*}{\columnwidth}{@{\extracolsep{\fill}}lrrr@{}}
    \toprule
    Controller & Detachments & \shortstack[r]{Net gain\\(vertices)} & \shortstack[r]{Nominal tracking\\RMSE (mm)}\\
    \midrule
    Nominal tracking & 608 & $+444$ & 4.4\\
    Holding-force CBF & 389 & $+721$ & 27.4\\
    Both CBFs & 354 & $+738$ & 119.0\\
    \bottomrule
    \end{tabular*}
    \vspace{-0.4cm}
    \end{table}

    Table~\ref{tab:ablation} counts each time a sheet vertex pulls free of the mold, including repeats. Net gain is the increase in attached vertices from start to finish, summed over runs.
    Pooling all three rates, we observed $42\%$ fewer detachments with both CBFs than with nominal tracking and $9\%$ fewer than with holding-force control alone.

    To relieve detachment loads at attached vertices, the QP can move the grippers away from their nominal targets $\mathbf p_{t,i}$. This can also increase holding forces. Tracking RMSE measures the deviation over both grippers and all time steps.

    With the holding-force CBF alone, $0.06\%$ of QP updates used slack and none required fallback. With both CBFs, $17.9\%$ used slack and $3.3\%$ triggered the zero-velocity fallback because the solver returned no numerically verified solution.

\subsection{Real-World Demonstration}
Two mobile manipulators, each with a 6-DoF arm on a 3-DoF omnidirectional base, supported a flexible tarp. Magnets emulated adhesion to the curved mandrel (Fig.~\ref{fig:composite_layup_real_world_snapshots}).
Each robot used the arm-frame twist $\boldsymbol\nu_i=[\mathbf0^\top,(R_i\mathbf u_i)^\top]^\top$. In Table~\ref{tab:settings}, $J_i$ is the whole-body Jacobian, the weight matrix $W_i$ favors base motion near arm reach limits, and $P$ selects three planar base and six joint rates, excluding the fixed lift.

During transport, the robots followed the operator around the mandrel. Limited vertical reach prevented full clearance in some poses.
In layup, the operator released the tarp and signaled each new attachment by voice. Robotic support freed both hands to smooth and fasten the tarp.
As the free span shortened, both grippers approached their reference attachments and finished within $1.5$~cm of their targets.
The model's filtered $F_{H,y}$ at the right gripper exceeded $30$~N once for less than a second, falling from $42$~N to below $5$~N (Fig.~\ref{fig:active-layup}). The upward load peaked at $5.9$~N, so all $190$ existing model attachments at the moment held.

\begin{figure}[!t]
    \centering
    \includegraphics[width=0.9\columnwidth]{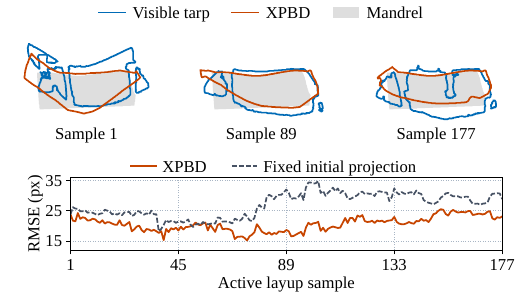}
    \caption{Visible tarp and projected XPBD outlines (top) and contour RMSE (bottom). At the depth of the mandrel center, each pixel in the $2048\times1536$ image spans about $5.1$~mm parallel to the image plane.}
    \label{fig:layup-camera}
\end{figure}

Because the controller estimates sheet shape without visual feedback, we used overhead images to check how closely the simulated outline followed the tarp during active layup (Fig.~\ref{fig:layup-camera}). In $177$ calibrated RGB frames sampled every $5$~s, we measured nearest-point distances between projected and color-segmented outlines, weighting frames and directions equally. Contour RMSE fell from $27.2$ pixels ($\approx 13.9$~cm) with the fixed initial projection to $20.8$ pixels ($\approx 10.6$~cm) with the evolving mesh. The final visible tarp mask overlapped $83\%$ of the projected mandrel. These image-plane measures include occlusions and cannot establish adhesion or 3-D drape.
\subsection{Runtime Performance}
In the trials, an Intel Core i9-10885H ran the controller at a target of $100$~Hz. An i7-13800H ran the simulations at a nominal $333$~Hz, publishing at $30$~Hz to limit network traffic.
Simulated transport averaged $100$~Hz for nominal tracking, $98$~Hz with force regulation and $94$~Hz with collision avoidance alone. Computing both Jacobians and enforcing both sets of constraints reduced the rate to $88$~Hz.
As layup does not use collision-avoidance computations, it averaged $99$~Hz in simulation and on the robots, close to the nominal tracking rate.
\section{Conclusion}
\label{sec:conclusion}
\looseness=-1
This paper presented a unified human-robot manipulation framework that combines safety-constrained transportation with attachment-aware robotic assistance for composite layup.
During transportation, PBD-informed CBF constraints regulate sheet-obstacle clearance and estimated holding-point forces. During layup, the robots adapt their holding positions to operator-specified attachment states, maintaining sheet tautness while limiting the holding forces and forces that could cause detachment from the mold.
Simulation experiments demonstrated the complementary roles of collision and force constraints and successful progressive sheet attachment on curved mold surfaces. Physical demonstrations with two mobile manipulators and a flexible surrogate sheet further established the feasibility of performing layup with a single human operator, reducing the need for manual sheet support.
The current framework relies on operator-specified attachment states and simulation-based estimates of sheet deformation and forces. Future work will investigate automatic attachment detection, improved physical feedback, and validation with actual composite materials and multilayer layups.



\renewcommand{\IEEEbibitemsep}{0pt plus .5pt minus 1pt}
\IEEEtriggeratref{2}
\bibliographystyle{IEEEtran}
\bibliography{99_bibliography/bib}

@article{2017flixeder_layup,
  author  = {Flixeder, Stefan and Gl{\"u}ck, Tobias and Kugi, Andreas},
  title   = {Force-based cooperative handling and lay-up of deformable materials: Mechatronic design, modeling, and control of a demonstrator},
  journal = {Mechatronics},
  year    = {2017},
  volume  = {47},
  pages   = {246--261},
  doi     = {10.1016/j.mechatronics.2016.10.003}
}

@article{2026terreran_draping,
  author  = {Terreran, Matteo and Gottardi, Alberto and Nicola, Giorgio and Zielinski, Dominik and Frommel, Christoph and Rehm, Matthias and Sabban, Jakob and Salemi, Giuseppe and Christ, Dieter and Eitzinger, Christian and Ghidoni, Stefano and Villagrossi, Enrico},
  title   = {A Human--Robot collaborative framework for draping of advanced composite materials},
  journal = {Journal of Manufacturing Systems},
  year    = {2026},
  volume  = {85},
  pages   = {455--472},
  doi     = {10.1016/j.jmsy.2026.01.018}
}

@article{2025villagrossi_planar,
  author  = {Villagrossi, Enrico and Franceschi, Paolo and Nicola, Giorgio and Pedrocchi, Nicola},
  title   = {Efficient human--robot collaborative manipulation of planar deformable objects},
  journal = {Journal of Manufacturing Systems},
  year    = {2025},
  volume  = {83},
  pages   = {963--975},
  doi     = {10.1016/j.jmsy.2025.11.011}
}

@inproceedings{2026ojanen_plies,
  author = {Ojanen, Rami and Fant-Male, James and Pieters, Roel},
  title = {Human-Guided Co-Manipulation of Carbon Fiber Plies},
  booktitle = {2026 IEEE 35th International Conference on Robot and Human Interactive Communication (RO-MAN)},
  pages = {1691--1698},
  year = {2026},
  doi = {10.1109/RO-MAN72286.2026.11714934}
}

@inproceedings{2024patel_layup,
  author    = {Patel, Rutvik and Kanyuck, Alec and McNulty, Zachary and Yu, Zeren and Carlson, Lisa and Heng, Vann and Johnson, Brice and Gupta, Satyandra K.},
  title     = {Automated Plan Refinement for Improving Efficiency of Robotic Layup of Composite Sheets},
  booktitle = {2024 IEEE 20th International Conference on Automation Science and Engineering (CASE)},
  year      = {2024},
  pages     = {3132--3139},
  doi       = {10.1109/CASE59546.2024.10711801}
}

@article{2024luque_cloth_mpc,
  author  = {Luque, Adri{\`a} and Parent, David and Colom{\'e}, Adri{\`a} and Ocampo-Martinez, Carlos and Torras, Carme},
  title   = {Model Predictive Control for Dynamic Cloth Manipulation: Parameter Learning and Experimental Validation},
  journal = {IEEE Transactions on Control Systems Technology},
  year    = {2024},
  volume  = {32},
  number  = {4},
  pages   = {1254--1270},
  doi     = {10.1109/TCST.2024.3362514}
}

@article{2026raei_monofold,
  author  = {Raei, Hamidreza and Zhao, Jianzhuang and De Momi, Elena and Ajoudani, Arash},
  title   = {{MonoFold}: Monocular Sim-to-Real Manipulation of Deformable Sheets With Compact Geometric Representations},
  journal = {IEEE Robotics and Automation Letters},
  year    = {2026},
  volume  = {11},
  number  = {12},
  pages   = {13869--13876},
  doi     = {10.1109/LRA.2026.3746129}
}

@article{2026ru_clothcode,
  author  = {Ru, Yingdong and Zhuang, Lipeng and Fan, Shiyu and He, Zhuo and Audonnet, Florent P. and Aragon Camarasa, Gerardo},
  title   = {{ClothCode}: Generative Modeling for Garment State Estimation and Dynamics Prediction},
  journal = {arXiv preprint arXiv:2610.14200},
  year    = {2026},
  doi     = {10.48550/arXiv.2610.14200}
}

@inproceedings{2026im_contact_state,
  author    = {Im, Sohyeon and Lee, Sangmoon},
  title     = {Contact-State Estimation for Residual Reinforcement Learning of Vision-Language-Action Models},
  booktitle = {Preprints of the 23rd IFAC World Congress},
  year      = {2026},
  pages     = {16944--16947},
}

@inproceedings{2024aksoy,
  author={Aksoy, Burak and Wen, John T.},
  booktitle={2024 IEEE International Conference on Robotics and Automation (ICRA)}, 
  title={Collaborative Manipulation of Deformable Objects with Predictive Obstacle Avoidance}, 
  year={2024},
  volume={},
  number={},
  pages={16766-16772},
  doi={10.1109/ICRA57147.2024.10609995}}

@article{2025aksoy,
  title={Planning and control for deformable linear object manipulation},
  author={Aksoy, Burak and Wen, John T.},
  journal={IEEE Transactions on Automation Science and Engineering},
  volume={23},
  year={2026},
  publisher={IEEE},
  pages={1093-1111},
  doi={10.1109/TASE.2025.3635685}
}

@inproceedings{2023he,
  title = {Plug-and-{{Play Software Architecture}} for {{Coordinating Multiple Industrial Robots}} and {{Sensors}} from {{Multiple Vendors}}},
  booktitle = {2023 {{IEEE}} 19th {{International Conference}} on {{Automation Science}} and {{Engineering}} ({{CASE}})},
  author = {He, Honglu and Aksoy, Burak and Saunders, Glenn and Wason, John and Wen, John T},
  year = {2023},
  month = aug,
  pages = {1--8},
  address = {{Auckland, New Zealand}},
  langid = {english},
  doi = {10.1109/CASE56687.2023.10260612}
}

@article{2018sanchez,
  title = {Robotic Manipulation and Sensing of Deformable Objects in Domestic and Industrial Applications: A Survey},
  shorttitle = {Robotic Manipulation and Sensing of Deformable Objects in Domestic and Industrial Applications},
  author = {Sanchez, Jose and Corrales, Juan-Antonio and Bouzgarrou, Belhassen-Chedli and Mezouar, Youcef},
  year = {2018},
  month = jun,
  journal = {The International Journal of Robotics Research},
  volume = {37},
  number = {7},
  pages = {688--716},
  issn = {0278-3649, 1741-3176},
  doi = {10.1177/0278364918779698},
  langid = {english}
}

@INPROCEEDINGS{2019ames,
  author={Ames, Aaron D. and Coogan, Samuel and Egerstedt, Magnus and Notomista, Gennaro and Sreenath, Koushil and Tabuada, Paulo},
  booktitle={2019 18th European Control Conference (ECC)}, 
  title={Control Barrier Functions: Theory and Applications}, 
  year={2019},
  volume={},
  number={},
  pages={3420-3431},
  doi={10.23919/ECC.2019.8796030},
  ISSN={},
  month={June},}

@article{2021yin,
  title = {Modeling, Learning, Perception, and Control Methods for Deformable Object Manipulation},
  author = {Yin, Hang and Varava, Anastasia and Kragic, Danica},
  year = {2021},
  month = may,
  journal = {Science Robotics},
  volume = {6},
  number = {54},
  issn = {2470-9476},
  doi = {10.1126/scirobotics.abd8803},
  urldate = {2022-05-10},
  langid = {english}
}

@article{2007muller,
  title = {Position Based Dynamics},
  author = {M{\"u}ller, Matthias and Heidelberger, Bruno and Hennix, Marcus and Ratcliff, John},
  year = {2007},
  month = apr,
  journal = {Journal of Visual Communication and Image Representation},
  volume = {18},
  number = {2},
  pages = {109--118},
  issn = {1047-3203},
  doi = {10.1016/j.jvcir.2007.01.005},
  langid = {english}
}

@inproceedings{2016macklin,
  title = {{{XPBD}}: Position-Based Simulation of Compliant Constrained Dynamics},
  shorttitle = {{{XPBD}}},
  booktitle = {Proceedings of the 9th {{International Conference}} on {{Motion}} in {{Games}}},
  author = {Macklin, Miles and M{\"u}ller, Matthias and Chentanez, Nuttapong},
  year = {2016},
  month = oct,
  pages = {49--54},
  publisher = {{ACM}},
  address = {{Burlingame California}},
  doi = {10.1145/2994258.2994272},
  isbn = {978-1-4503-4592-7},
  langid = {english}
}

@inproceedings{2019macklin,
  title = {Small Steps in Physics Simulation},
  booktitle = {Proceedings of the 18th Annual {{ACM SIGGRAPH}}/{{Eurographics Symposium}} on {{Computer Animation}}},
  author = {Macklin, Miles and Storey, Kier and Lu, Michelle and Terdiman, Pierre and Chentanez, Nuttapong and Jeschke, Stefan and M{\"u}ller, Matthias},
  year = {2019},
  month = jul,
  pages = {1--7},
  publisher = {{ACM}},
  address = {{Los Angeles California}},
  doi = {10.1145/3309486.3340247},
  isbn = {978-1-4503-6677-9},
  langid = {english}
}

@misc{discregrid,
   author = {Koschier, Dan and others},
   title = {{Discregrid Library}},
   howpublished = {\url{https://github.com/InteractiveComputerGraphics/Discregrid}},
   year = {n.d.},
   note = {{MIT} License}
}

@INPROCEEDINGS{2015kruse,
  author={Kruse, Daniel and Radke, Richard J. and Wen, John T.},
  booktitle={2015 IEEE International Conference on Robotics and Automation (ICRA)}, 
  title={Collaborative human-robot manipulation of highly deformable materials}, 
  year={2015},
  volume={},
  number={},
  pages={3782-3787},
  doi={10.1109/ICRA.2015.7139725}}

@article{2020mcconachiea,
  title = {Manipulating Deformable Objects by Interleaving Prediction, Planning, and Control},
  author = {McConachie, Dale and Dobson, Andrew and Ruan, Mengyao and Berenson, Dmitry},
  year = {2020},
  month = jul,
  journal = {The International Journal of Robotics Research},
  volume = {39},
  number = {8},
  pages = {957--982},
  issn = {0278-3649, 1741-3176},
  doi = {10.1177/0278364920918299},
  langid = {english}
}

@phdthesis{2020-YC-thesis,
  author = {Peng, Yuan-Chih},
  advisor = {Wen, John T.},
  title = {Human-Robot Collaboration for Object Manipulation in Manufacturing},
  year = {2020},
  isbn = {9798582526018},
  school={Rensselaer Polytechnic Institute},
  address = {USA}
}

@phdthesis{aksoy2025-thesis,
  title={A Unified Architecture and Control Framework for Safe and Collaborative Human-Robot Manipulation of Deformable Objects},
  author={Aksoy, Burak},
  year={2025},
  school={Rensselaer Polytechnic Institute},
  address={USA},
}

\vfill

\end{document}